\documentclass[10pt,twocolumn,letterpaper]{article}
\usepackage[pagenumbers]{cvpr}
\usepackage{amsmath,amssymb,booktabs,multirow}
\usepackage{graphicx}
\usepackage{tikz}
\usetikzlibrary{arrows.meta,positioning,fit,calc,backgrounds}
\usepackage{subcaption}
\usepackage{array,tabularx,longtable}
\usepackage{microtype}
\usepackage{placeins}
\clearcaptionsetup{sub}
\definecolor{cvprblue}{rgb}{0.21,0.49,0.74}
\usepackage[pagebackref,breaklinks,colorlinks,allcolors=cvprblue]{hyperref}

\newcommand{\IoU}{\operatorname{IoU}}

\title{Don't Judge a Box by Its IoU: Truncation Breaks Segment Anything}
\author{Simon Rav\'e$^{1}$\qquad Pejman Rasti$^{1,2}$\qquad David Rousseau$^{1,2}$\\
$^{1}$LARIS University of Angers\qquad $^{2}$UMR INRAe-IRHS\\
Angers, France\\
{\small\ttfamily \{simon.rave,pejman.rasti,david.rousseau\}@univ-angers.fr}}
\hypersetup{pdftitle={Don't Judge a Box by Its IoU: Truncation Breaks Segment Anything},pdfauthor={Simon Rav\'e, Pejman Rasti, David Rousseau},pdfsubject={},pdfkeywords={}}
\begin{document}
\maketitle
\begin{abstract}
Promptable segmentation models such as the Segment Anything Model (SAM) turn a prompt, often a bounding box, into an object mask. In practice the box comes from a human annotator, a detector or a vision-language model (VLM), and it is rarely perfect. Many methods therefore build on SAM to make it robust to such boxes. However, they often measure box error by its overlap (IoU) with the ground-truth box. This number can be the same for a box that adds background and one that cuts off part of the object. Here, we show that, at equal box IoU, the final mask depends on this difference, and that truncation is the most damaging error. Yet real prompters truncate far less often: on natural images they truncate at most 30\% of their boxes, whereas the standard box perturbation used to evaluate methods such as Stable-SAM truncates 85\%. Synthetic evaluation therefore overstates the gains of robust methods and can change their ranking. We instead fit a box generator on real boxes. Its boxes rank methods closer to human boxes than the standard perturbation does, and we use them to train a small head on a frozen SAM that adjusts the embedding of each box. Trained only on COCO and applied to SAM~2.1, it raises the mask IoU of truncating human boxes from 60.9 to 70.5 and of all human boxes from 76.8 to 80.1, above Stable-SAM even when it is retrained on our boxes, and with fewer good masks damaged.

\end{abstract}

\section{Introduction}
\label{sec:introduction}

\begin{figure*}[t]
\centering
\includegraphics[width=\textwidth]{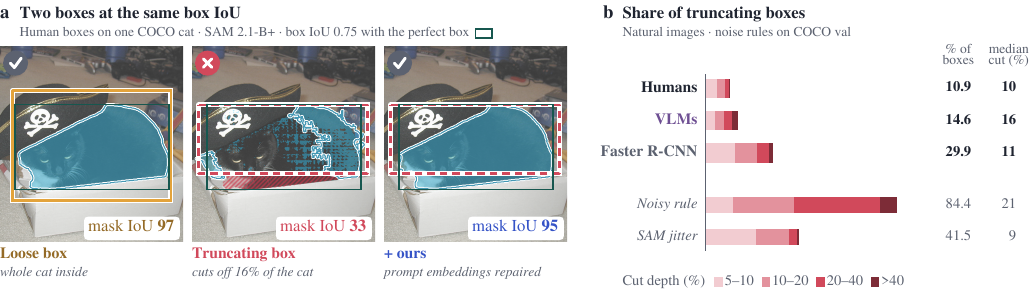}
\caption{\textbf{Box IoU hides the cut, and real prompters cut far less often than noisy boxes.} (a)~A loose and a truncating human box~\cite{breps} on one COCO cat, both at box IoU 0.75 with the perfect box (dark green, the tightest box around the object), and our correction on the same truncating box. Hatched: the part of the cat outside the box. Numbers are mask IoU in points, on SAM~2.1-B+. (b)~Share of truncating boxes, which leave more than 5\% of the object outside, split by this fraction (the cut depth), with their median cut depth. Bold: real prompters. Italic: synthetic boxes, the noisy boxes used to test Stable-SAM (noisy rule) and SAM's training noise (SAM jitter).}
\label{fig:teaser}
\end{figure*}

Promptable segmentation models such as the Segment Anything Model (SAM)~\cite{sam,sam2,sam3} can produce accurate object masks from a single bounding box. However, real boxes are rarely perfect. A human annotator spends only a few seconds on each box~\cite{breps}, and the box can now also come from a detector or a vision-language model (VLM) that calls the segmenter as a tool~\cite{groundedsam,segzero}. Many methods have been developed to make the segmenter more robust to imperfect prompts~\cite{stablesam,robox,ppsam, tetris,rclicks,breps}. However, most of them use synthetic perturbations with a severity measured by the noise level, the scale or the intersection-over-union (IoU) with the ground-truth box.

But does box IoU tell us how difficult a prompt is for the segmenter? Consider two boxes with the same IoU relative to the ground-truth box. One contains the entire object but includes extra background, while the other cuts off part of the object. \Cref{fig:teaser}a illustrates this difference: two boxes with an IoU of 0.75 with the perfect box lead to mask IoUs of 97 and 33, respectively. Box IoU and its common variants~\cite{giou,diou} measure geometric agreement between boxes, but do not distinguish excluded object regions from extra background. This suggests that the type of box error matters as much as its magnitude, and raises two questions: which errors are most harmful to segmenters, and how often do they occur in practice?

We study these questions using bounding boxes from human annotators, object detectors, and VLMs. We distinguish boxes that are tight, loose, or truncating. A loose box contains the object but includes extra background, whereas a truncating box excludes part of it. We measure the fraction of the object excluded by a box, which we call its cut depth (\cref{eq:cut}). We find that truncation is more harmful than other box errors. At equal box IoU, truncating human boxes on natural images lose 8.3 points of mask IoU, and VLM boxes on COCO 2.7, relative to the same boxes with their cut sides extended beyond the object. The loss increases with cut depth, and more than 80\% of masks fail, with a mask IoU below 50, when a box excludes over 40\% of the object (\cref{fig:cut}a).

To test whether truncation itself is the cause of these failures, we move only the cut sides of each truncating box out to the object boundary. In \cref{fig:cut}b, this oracle correction raises the mask IoU of truncating human boxes on natural images by 14.0 points on SAM~2.1, whereas adding the same area along the uncut sides makes the masks worse.

If truncation drives failure, what matters in practice is how often real boxes truncate. On natural images, the crowd workers of the BREPS benchmark~\cite{breps} truncate 10.9\% of their boxes, VLMs 14.6\%, and Faster R-CNN 29.9\%. In contrast, the synthetic perturbations used to evaluate methods such as Stable-SAM produce truncating boxes roughly 85\% of the time (\cref{fig:teaser}b). When we evaluate Stable-SAM~\cite{stablesam} and RoBox-SAM~\cite{robox} on SAM~2.1, both achieve substantially larger gains on synthetic boxes than on real ones (\cref{tab:benchmark}). Matching the box IoU of synthetic and human boxes on the same objects leaves most of this difference, and also matching their box types removes most of it. The protocol also changes the ranking of the best methods, and we find that the benchmark made using synthetic boxes agrees only weakly with one made using real boxes from BREPS~\cite{breps}.

These findings suggest two changes. First, a benchmark should draw boxes with the error mix of real prompters. We fit a generator on real boxes from two detectors and two VLMs, and its boxes rank methods closer to real prompts, although each synthetic benchmark favors models trained on its own boxes. Second, a correction should repair truncating boxes without enlarging the masks of the others. We act on SAM's prompt embeddings rather than on the box itself. A small head reads the decoder tokens from a first pass of the frozen segmenter and offsets the two corner tokens of the box.

Our contributions are threefold:
\begin{itemize}
    \item We show that box IoU hides a major source of segmentation failure, truncation, across human, detector and VLM prompts, and that the loss grows with cut depth (\cref{sec:c1}).
    \item We show that synthetic perturbations truncate far more often than real prompters, that this mix changes the apparent gains and rankings of robust methods, and that a benchmark fitted on real boxes agrees better with real prompts on the configurations we test (\cref{sec:c2,sec:c3,sec:calibrated}).
    \item We introduce a small correction of box-prompt embeddings trained using a box generator fitted to real detector and VLM boxes. It improves segmentation from real prompts while harming fewer good masks than Stable-SAM (\cref{sec:method}).
\end{itemize}

\section{Related work}
\label{sec:related}

\paragraph{Promptable segmentation.}
Early interactive methods take a box drawn around the object and fix the pixels outside it as background~\cite{grabcut}, or assume that the box bounds the object tightly~\cite{lempitsky2009boxprior}. Deep interactive segmentation then learns to segment from clicks~\cite{dios,brs,fbrs,ritm,focalclick,simpleclick}, boxes~\cite{deepgrabcut,iog} and extreme points~\cite{dextr}. These methods train on simulated prompts, placed at random or on the errors of the current mask~\cite{dios,mahadevan2018iterative,ritm}. SAM~\cite{sam} brings this setting to a very large scale and defines promptable segmentation, where any prompt should give a valid mask. Nowadays the box often comes from another model. Grounded SAM~\cite{groundedsam} passes the boxes of an open-vocabulary detector~\cite{groundingdino} to SAM, and recent vision-language models (VLMs) output a box and points for SAM to segment~\cite{sam4mllm,segzero,visionreasoner,samr1,samveteran}. These boxes are rarely perfect, yet the segmenters train only with perfect or slightly perturbed boxes~\cite{sam,sam2,sam3,hqsam,sammed2d,medsam}, so they rarely see boxes representative of real prompters. We study the SAM family because it is the most widely used family of promptable segmenters and is trained at the largest scale.

\paragraph{Describing box errors.}
Box IoU measures how well a box fits an object in detection, and its variants make it a better loss for box regression~\cite{giou,diou}. These measures are symmetric, which suits scoring a prediction~\cite{boundaryiou} but can give the same score to a box that only adds background and to one that cuts off part of the object. Other fields penalize these two errors differently. Text detection asks a box to cover most of the text but lets much of the box lie outside it~\cite{deteval,icdar2013}, and TIoU scales the IoU by the fraction of the text that the box keeps~\cite{tiou}. Studies of box prompts instead measure the magnitude of a box error~\cite{sam,hqsam,stablesam,breps,medsam,robox,ppsam,huang2024sam}. A few studies find that shrinking the box hurts more than enlarging it~\cite{sampd,martin2025melanoma,li2025medsam,ppboost}, and SAMAug~\cite{samaug} concludes that SAM assumes the box encloses the object. Yet these studies do not control for IoU, and the direction of the effect changes with the model and the target~\cite{medpixel,lazo2026prompt,chen2025tta}. In this work, we describe a box by how much of the object it cuts off and by its size, and we compare boxes at the same IoU and on the same object.

\paragraph{Robustness to prompt errors.}
Drawing a perfect box is hard because its corners often lie outside the object~\cite{extremeclicking}, and how close a crowd box is to the perfect box is only weakly related to its mask quality~\cite{breps}. Real clicks also differ from simulated ones~\cite{tetris,rclicks,quesada2024benchmarking}, so benchmarks built on simulated prompts can be over-optimistic~\cite{benenson2019large,rclicks}. Some methods combine the masks of several perturbed boxes~\cite{samu,fnpcsam,saif}, and others make SAM robust to box errors. Stable-SAM~\cite{stablesam} learns where the frozen decoder should sample image features when the box is noisy, and RoBox-SAM~\cite{robox} and PP-SAM~\cite{ppsam} train on shifted or enlarged boxes. These methods train and test on synthetic perturbations and gain much there. On detector boxes, Stable-SAM stays on par with SAM~\cite{stablesam}, and PA-SAM~\cite{pasam} gains about one point. In this work, we measure how often real prompters and synthetic boxes cut the object, split the gains of robust methods by box type, and test whether a benchmark with the box types of real prompters ranks methods closer to real prompts.

\paragraph{Correcting the prompt.}
Instead of making the segmenter robust, some works correct the box before segmenting again. RoBox-SAM~\cite{robox} learns four offsets that move the box toward the perfect box, and the concurrent SRPR-Net~\cite{srprnet} moves detector boxes with image and text features before a fine-tuned SAM. PerSAM~\cite{persam} feeds the first mask and its bounding box back into the same decoder without training. SAMRefiner~\cite{samrefiner}, SEE~\cite{he2025concealed} and CamoSAM2~\cite{camosam2} use hand-set rules to grow the sides of a box taken from a coarse mask. Other works keep SAM frozen and learn the prompt itself, such as the position of a click~\cite{rpsam2} or the embeddings and decoder tokens for a new domain~\cite{autosam,sam2rad,ssprompt,ptsam}. However, these works either move the prompt or replace it with one learned for a new domain. In this work, we keep the segmenter frozen and train a small head that reads a first pass of the segmenter and offsets the two corner tokens of the given box.

\section{Analysis of box errors}
\label{sec:box-errors}

\subsection{Describing a box error}
\label{sec:errors}

Box IoU does not say whether a box contains the object. Let $O$ be the pixels of an object, and let the perfect box $G$ be the smallest box that contains $O$. A box $P$ covers a share $c=|P\cap G|/|G|$ of $G$, and a share $q=|P\cap G|/|P|$ of $P$ lies inside $G$. The box IoU is then
\begin{equation}
\IoU(P,G)=\Big(\frac{1}{c}+\frac{1}{q}-1\Big)^{-1}.
\label{eq:iou}
\end{equation}
Since box IoU is symmetric in $c$ and $q$, it cannot distinguish a box that encloses $G$ with twice its area from one contained in $G$ with half its area. Both have an IoU of 0.5, although only the latter excludes object pixels.

We separate a cut from extra background with two numbers. The cut depth
\begin{equation}
d=1-\frac{|P\cap O|}{|O|}
\label{eq:cut}
\end{equation}
is the fraction of the object pixels outside the box. It is the mask version of $1-c$, which text detection already penalizes~\cite{deteval,tiou}. The size $|P|/|G|$ compares the area of the box with that of the perfect box. We use these two numbers to sort boxes into three types. A box is \emph{truncating} if it cuts off more than 5\% of the object ($d>5\%$). Otherwise it contains nearly all of the object, and it is \emph{loose} if it is also at least 15\% larger than the perfect box ($|P|/|G|\geq1.15$), and \emph{tight} if it is close to the perfect box. The 5\% and 15\% margins keep boxes that are off by a few pixels, which matters on small objects, from counting as truncating or loose. Sec.~B of the supplement tests other values.

\paragraph{Boxes and masks.}
We call the source of a box its prompter. We score a mask by its IoU with $O$, the mask IoU, in points, and say that it fails when its mask IoU is below 50. The failure rate is the share of masks that fail. We use the 25,000 human boxes from BREPS~\cite{breps}, where crowd workers draw boxes on desktop and mobile devices for 50 objects in each of ten datasets~\cite{grabcut, berkeley,davis,coco,pascalvoc,ade20k,tetris,acdc,buid,medscribble}. We also gather boxes from three VLMs, Rex-Omni~\cite{rexomni}, Locate\-Anything-3B~\cite{locateanything} and Qwen3.8-27B~\cite{qwen38}. They receive one request per image with the class list and must box every instance. We run the VLMs on 19 datasets: COCO, PASCAL VOC, seven BREPS image sets, six domain-specific datasets~\cite{isaid,ocid,pannuke,airleish,trashcan, seginw} and four datasets with high-quality masks~\cite{dis, coift,hrsod,thinobject}. We match the VLM boxes one-to-one to the ground-truth objects at a box IoU of at least 0.3 and discard the rest, which keeps 306{,}563 of 812{,}951 candidate boxes. We match in the same way the boxes with a score of at least 0.3 of Faster R-CNN~\cite{fasterrcnn}, RetinaNet~\cite{retinanet}, FCOS~\cite{fcos} and YOLOS-B~\cite{yolos} on COCO val and of Grounding DINO~\cite{groundingdino} on the 19 datasets. Our noisy boxes follow the protocol of Stable-SAM~\cite{stablesam}, which shifts and rescales the perfect box by up to 40\% until its box IoU falls in 0.5 to 0.6 or 0.6 to 0.7, with three boxes per bin. SAM jitter, the training noise of SAM~2~\cite{sam2}, moves each corner coordinate by up to 10\% of the box side and at most 20 pixels at input size 1{,}024.

\begin{figure*}[t]
\centering
\includegraphics[width=\textwidth]{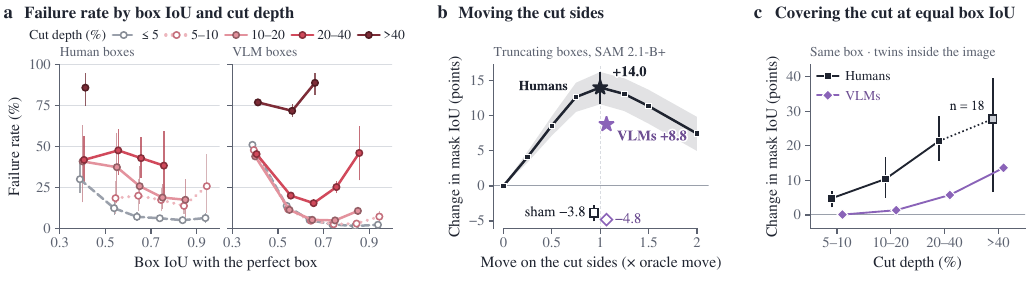}
\caption{\textbf{At equal box IoU, deeper cuts fail more, and only covering the cut repairs the mask.} (a)~Failure rate (mask IoU below 50) of SAM~2.1-B+ by box IoU and cut depth, hiding cells with fewer than 30 boxes. (b)~Change in mask IoU of truncating boxes when the cut sides move part of the way to the perfect box, all the way (star, oracle correction) or beyond it. Open markers: the sham correction, which adds the same area on uncut sides. (c)~Change in mask IoU from a truncating box to its twin, whose cut sides move past the object until the box IoU is back to its value. Grey marker: fewer than 30 boxes. Human boxes: natural images. VLM boxes: COCO val in (c). Bars, bands: 95\% intervals.}
\label{fig:cut}
\end{figure*}

\subsection{Box IoU hides the cut}
\label{sec:c1}

We first examine whether truncation explains segmentation failures beyond what box IoU captures. Across human boxes on natural images, the failure rate increases with cut depth: 86\% of boxes that exclude more than 40\% of the object fail (\cref{fig:cut}a). This trend persists when controlling for box IoU. Within every box-IoU bin of \cref{fig:cut}a, truncating human boxes fail more often than boxes that contain nearly all of the object, and deeper cuts generally lead to more failures.

To isolate the effect of truncation at equal box IoU, we compare each truncating box with a twin whose cut sides are extended beyond the object while preserving its box IoU. When such a twin fits inside the image, it improves mask IoU by 8.3 points for human boxes and 2.7 for VLM boxes, with larger gains for deeper cuts (\cref{fig:cut}c).

We next test whether recovering the excluded object regions is sufficient to improve segmentation. An oracle correction that moves only the cut sides to the object boundary raises mask IoU by 14.0 points on truncating human boxes of natural images (\cref{fig:cut}b). In contrast, a control that adds the same area along uncut sides, the sham correction, lowers it by 3.8 points. The improvement therefore comes from including the missing object regions, rather than simply enlarging the box.

This effect is consistent across segmenters. Within the same dataset and box-IoU bin, truncating human boxes have a failure rate 12.1 to 17.6 points higher than other boxes across SAM~2.1 Tiny to Large, SAM~3, and SAM~3.1~\cite{sam31}, with no clear trend in model size. The difference is smaller for VLM and detector boxes, partly because many VLM boxes that contain the target also enclose another instance (Sec.~B of the supplement).

\subsection{Real prompters cut less often}
\label{sec:c2}

How often do these harmful errors occur in practice? We find that standard synthetic boxes truncate much more frequently than real prompts. On COCO val, 84.4\% of the noisy boxes used to evaluate Stable-SAM truncate the object, compared with 29.9\% of Faster R-CNN boxes. On natural images, only 14.6\% of VLM boxes and 10.9\% of human boxes truncate the object (\cref{fig:teaser}b).

Real cuts are also typically shallower, with a median depth of 10\% for human boxes and 16\% for VLM boxes against 21\% for noisy boxes.

\begin{figure}[t]
\centering
\includegraphics[width=\columnwidth]{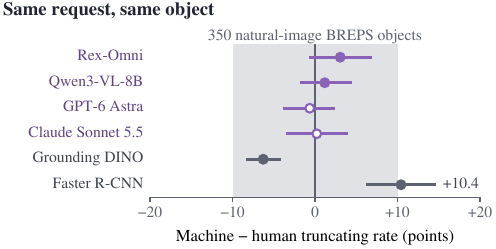}
\caption{\textbf{Asked for the same object, VLMs cut about as often as humans.} Truncation rate of each machine minus that of the 50 human boxes of the same object, with 95\% intervals, on the 350 natural-image objects of BREPS. Purple: VLMs~\cite{rexomni,qwen3vl,gpt6astra,sonnet55}. Grey: detectors. Band: margin of 10 points on this difference. Open markers: closed-source models.}
\label{fig:prompters}
\end{figure}

These comparisons also depend on which objects each source selects. VLMs search for every instance of a requested class, so we also ask four VLMs for the objects of the human annotators with a referring phrase. Their truncation rates then stay close to the human rate (\cref{fig:prompters}), and the test rules out differences larger than about 10 points.

\begin{figure}[t]
\centering
\includegraphics[width=\columnwidth]{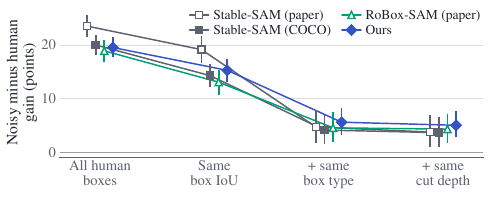}
\caption{\textbf{Box type, not box IoU, explains most of the gain gap between noisy and human boxes.} Gain over SAM~2.1-B+ on noisy boxes (box IoU 0.5 to 0.7) minus gain on human boxes. Left: all human boxes. Then only human boxes with box IoU 0.5 to 0.7, with noisy boxes weighted to match them in box IoU, then also in box type, then also in cut depth. (paper): the published recipe. (COCO): trained on COCO. Ours: the head of \cref{sec:method}. Bars: 95\% intervals.}
\label{fig:gains}
\end{figure}

\begin{table*}[t]
\centering
\footnotesize
\setlength{\tabcolsep}{2.5pt}
\renewcommand{\arraystretch}{0.94}\setlength{\aboverulesep}{0.25ex}\setlength{\belowrulesep}{0.4ex}
\begin{tabular}{@{}l*{10}{c}rlcc@{}}
\toprule
 & \multicolumn{4}{c}{Human boxes} & \multicolumn{4}{c}{VLM boxes} & Perfect & Noisy & Added &  & GFLOPs & ms per \\
\cmidrule(lr){2-5}\cmidrule(lr){6-9}
 & all & trunc. & tight & loose & all & trunc. & tight & loose & box & boxes & params & Acts on & ($\times$) & box \\
\midrule
\multicolumn{15}{@{}l}{\emph{Methods on the frozen SAM~2.1-B+}} \\
SAM~2.1-B+ & 76.8 & 60.9 & 81.2 & 76.6 & 76.2 & 55.2 & 87.0 & 66.2 & 83.0 & 56.7 &  &  & 1.00 & 3.1 \\
Prompt-TTA & 77.0 & 61.2 & 81.2 & 76.8 & 76.3 & 55.8 & \textbf{87.1} & 66.5 & \underline{83.1} & 57.3 & 0 & box copies & 1.56 & 29.3 \\
Second pass, mask & 76.8 & 61.6 & 81.4 & 76.0 & 76.2 & 55.2 & \textbf{87.1} & 66.1 & 82.9 & 56.8 & 0 & first mask & 1.07 & 5.4 \\
Second pass, box $\cup$ mask & 76.2 & 63.8 & 80.5 & 74.8 & 76.4 & 57.2 & 86.9 & 66.4 & 82.0 & 61.0 & 0 & box & 1.07 & 5.4 \\
SAMRefiner & 75.7 & 65.8 & 78.5 & 75.5 & 76.3 & 58.7 & 85.3 & 66.8 & 78.2 & 62.2 & 641M & mask (+ViT-H) & 9.94 & 47.3 \\
Phoenix & 73.2 & 63.0 & 75.6 & 73.1 & 75.5 & 58.1 & 85.5 & 65.6 & 79.4 & 62.2 & 641M & mask (+ViT-H) & 9.85 & 24.0 \\
RoBox-SAM (paper) & 78.6 & 67.0 & 80.6 & \textbf{80.1} & 71.3 & 54.4 & 81.1 & 61.6 & 71.8 & 62.4 & 1.11M & box, points, features & 1.51 & 8.8 \\
Stable-SAM (paper) & 74.9 & 68.8 & 79.6 & 72.1 & 76.2 & \textbf{63.7} & 85.0 & 64.0 & 79.2 & \underline{71.0} & 0.42M & decoder attention & 1.03 & 6.1 \\
\quad (COCO) & 78.7 & \underline{69.8} & 81.9 & 78.3 & \underline{76.7} & 60.5 & 86.1 & 66.6 & 81.5 & 69.6 & 0.42M & decoder attention & 1.03 & 6.1 \\
\quad (COCO) on generated boxes & \underline{79.0} & 67.0 & \underline{82.8} & 78.7 & 76.4 & 57.5 & 86.4 & \underline{67.0} & 82.2 & 61.4 & 0.42M & decoder attention & 1.03 & 6.1 \\
Ours & \textbf{80.1} & \textbf{70.5} & \textbf{83.7} & \underline{79.9} & \textbf{77.5} & \underline{61.1} & 86.8 & \textbf{68.5} & \textbf{83.6} & \textbf{71.5} & 0.76M & prompt only & 1.07 & 8.0 \\
\midrule
\multicolumn{15}{@{}l}{\emph{Other segmenters (not ranked)}} \\
SAM~2.1-L & 77.7 & 60.2 & 81.4 & 78.9 & 75.9 & 55.1 & 86.4 & 67.0 & 82.6 & 55.6 &  &  & 2.69 & 3.2 \\
HQ-SAM~2-L & 79.1 & 62.0 & 83.6 & 79.7 & 77.2 & 56.2 & 88.0 & 69.0 & 84.2 & 54.7 &  &  & 2.78 & 3.7 \\
SAM~3 & 77.1 & 58.2 & 80.5 & 78.4 & 76.2 & 54.6 & 87.8 & 67.6 & 83.8 & 52.0 &  &  & 6.16 & 3.0 \\
\bottomrule
\end{tabular}

\caption{\textbf{Robust methods gain far more on noisy boxes than on real ones, where our correction leads.} Mask IoU in points, as means over the 10 BREPS datasets for human boxes and over the 19 datasets otherwise. Trunc., tight and loose: the boxes of one type. Noisy boxes: the test boxes of Stable-SAM. (paper): the published recipe, trained on COCO for RoBox-SAM. Others train on COCO. On generated boxes: Stable-SAM~(COCO) trained on our generated boxes. Ours: the correction head of \cref{sec:method}, also trained on COCO only, with three seeds on human boxes and seed 0 elsewhere. GFLOPs per COCO image, relative to SAM~2.1-B+, include the image encoder, and the time per box excludes it. Bold: best, underline: second best on SAM~2.1-B+. Differences in the text are computed before rounding.}
\label{tab:benchmark}
\end{table*}

\subsection{Noisy boxes overstate robust gains}
\label{sec:c3}

The mismatch between synthetic and real prompts has consequences for evaluating the robustness of segmenters to box errors. Since synthetic boxes truncate much more frequently, they favor methods whose improvements come primarily from repairing cuts. Across the 57 sets of VLM boxes, the gains of Stable-SAM~(COCO) and our correction increase with the proportion of truncating prompts, with Pearson correlations of 0.71 and 0.49.

A natural objection is that noisy boxes are simply harder. To test it, we compare both sources within the 281 natural-image BREPS objects that carry them, at the box IoU of 0.5 to 0.7 where noisy boxes exist (\cref{fig:gains}). Matching the box-IoU distributions leaves 69 to 81\% of the gap between the gains on the two sources for all four methods, and SAM~2.1-B+ still scores 60.8 on noisy boxes against 78.0 on human boxes. Also matching the box types closes most of what remains and brings SAM~2.1-B+ to 73.5, whereas also matching cut depths changes little, and every interval still excludes zero. Within this pool, box IoU therefore misses most of the difference between the two sources, and the mix of box types accounts for most of it.

This mismatch can change how methods compare. With their published recipes, Stable-SAM beats RoBox-SAM by 8.6 points on noisy boxes and loses by 3.7 on human boxes, although most of this loss comes from the medical sets and it stays ahead on VLM boxes (\cref{tab:benchmark}). On natural images, its lead over RoBox-SAM falls from 5.6 points on noisy boxes to $-$1.1 on human boxes, and its gain over SAM~2.1-B+ from 20.8 to 1.0. Synthetic benchmarks thus disproportionately reward methods that repair truncation, while their value for real prompts depends on how often and how deeply the prompter cuts.

\section{A calibrated benchmark}
\label{sec:calibrated}

\Cref{sec:c3} shows that noisy boxes reward cut repair far more than real prompts do. To test whether a benchmark can avoid this, we need synthetic boxes with the errors of real prompters. Such boxes can also train a correction (\cref{sec:method}).

\begin{figure}[t]
\centering
\includegraphics[width=\columnwidth]{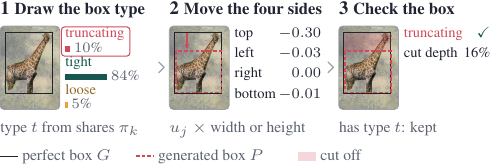}
\caption{\textbf{Overview of our box generator.} It draws a box in three steps. (1)~The type is drawn with the shares $\pi_k$ of real boxes on similar objects. (2)~Each number is the move $u_j$ of one side, in widths or heights of the perfect box $G$. The top side moves into the object by 30\% of the height of $G$ and cuts the neck. (3)~16\% of the object is outside the box, more than 5\%, so the box is truncating, as drawn.}
\label{fig:generator}
\end{figure}

\paragraph{The box generator.}
Real prompters are slow and expensive and can miss objects, so we build a generator that draws a realistic box for any object (\cref{fig:generator}). We fit it on around 50{,}000 boxes that Faster R-CNN~\cite{fasterrcnn}, Grounding DINO~\cite{groundingdino}, Qwen3-VL~\cite{qwen3vl} and Rex-Omni~\cite{rexomni} give on nearly 2{,}500 COCO training images~\cite{coco}, and we use no human box. Rex-Omni is also one of our evaluation VLMs. We keep it to fit on more boxes, since refitting the generator without it changes the gains by at most 0.1 points. The generator learns how real boxes differ from the perfect box $G$ and draws a new box in three steps.

First, the generator draws the type $t$ of the box: truncating, tight or loose. How often each type occurs depends on the object. We therefore group objects by the object size $s=\sqrt{|G|}$, the crowding (the part of $G$ covered by other objects) and the fill (the part of $G$ covered by the object itself), and we draw $t$ with the shares $\pi_k$ of the three types among real boxes on objects of the same group $k$.

Second, it moves the four sides of $G$. Side $j$ moves by $u_j$ times the width or height of $G$, and a negative $u_j$ moves it into the object. We draw the four moves $u=(u_1,\dots,u_4)$ together rather than one by one, so that they stay correlated as in real boxes: $u\sim p(u\mid t,s)$, a distribution that we fit on real boxes of type $t$ on objects of size close to $s$ (a Gaussian copula). Real boxes also often cut an object where it is thin, like the neck of the giraffe in \cref{fig:generator}. When the box is truncating, a side that cuts the object is therefore usually moved to the thinnest place nearby.

Third, it checks the box. The same moves can cut a large part of one object and almost nothing of another, so the new box does not always have type $t$. When it does not, the generator draws the moves again. It also rejects at random some boxes that do have type $t$, which brings the cut depth of truncating boxes, the size $|P|/|G|$ of loose boxes and the box IoU of tight boxes close to those of real boxes.

To validate our generator, we train a classifier to tell generated boxes from real ones~\cite{c2st}, and it reaches an AUC of 0.53 to 0.63 depending on the type, where 0.5 means they are indistinguishable. It reaches 0.54 to 0.70 between two real prompters and 0.86 to 0.92 for noisy boxes.

\begin{figure}[t]
\centering
\includegraphics[width=\columnwidth]{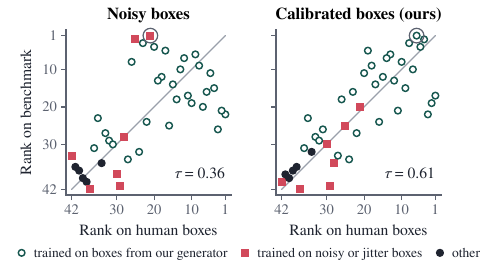}
\caption{\textbf{The calibrated benchmark ranks configurations closer to human boxes than noisy boxes do.} Rank of 42 configurations on each synthetic benchmark and on human boxes from BREPS~\cite{breps}. Circled: each benchmark's top pick. Open circles are variants of our head and Stable-SAM trained on generated boxes. Squares are trained on noisy, shifted or jitter boxes~\cite{stablesam,robox,sam2}. Others are SAM~2.1-B+, its second passes and our head trained on real prompter boxes. $\tau$: Kendall rank correlation.}
\label{fig:ranking}
\end{figure}

\paragraph{Ranking methods.}

We draw three boxes per object of COCO val from the frozen generator, of which 26.8\% are truncating, and ask whether this calibrated benchmark ranks methods as real prompts do. We rank 42 configurations, fixed before computing any ranking, with seeds averaged: SAM~2.1-B+, its training-free second passes, Stable-SAM and RoBox-SAM with both recipes, Stable-SAM trained on generated boxes, and the heads of our ablations (Sec.~H of the supplement).

\Cref{fig:ranking} shows that the calibrated ranking follows the human one better than the noisy ranking does. It gets a Kendall rank correlation of 0.61, close to the 0.60 between the human and VLM rankings, against 0.36 for noisy boxes. The top pick of noisy boxes is 21st on human boxes whereas the calibrated pick is 6th. On the 12 configurations not trained on generated boxes, the calibrated benchmark still agrees better, 0.55 against 0.18.

\section{Correcting the box prompt}
\label{sec:method}

\Cref{sec:box-errors} sets the requirements for a correction. A cut harms the mask much more than extra background (\cref{sec:c1}), but most real boxes contain the object (\cref{sec:c2}), so a correction should repair the cut without enlarging the masks of the other boxes.

\subsection{The correction head}
\label{sec:correction}

\begin{figure*}[t]
\centering
\includegraphics[width=\textwidth]{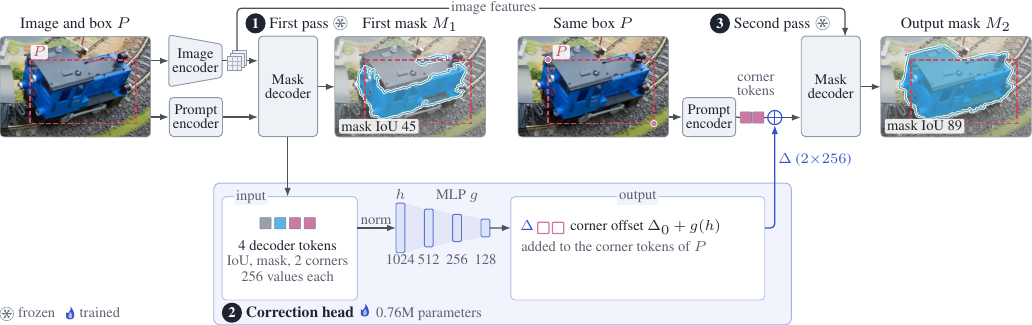}
\caption{\textbf{Our correction head applied to SAM~2.1.} (1)~SAM~2.1 decodes the given box $P$ into a mask $M_1$. (2)~A small head reads four tokens of the mask decoder (both corner tokens, the mask token and the IoU token) and predicts an offset $\Delta$ for the two corner tokens of the box. (3)~SAM~2.1 decodes the same box $P$ again, with $\Delta$ added to its corner tokens. Mask IoU in points.}
\label{fig:method}
\end{figure*}

\paragraph{Reading the first pass.}
Our correction head, illustrated in \cref{fig:method}, uses the outputs of the mask decoder of SAM~2.1~\cite{sam2}. The frozen segmenter first decodes a box $P$ into a mask $M_1$. In its two-way decoder, box-corner tokens and learned output tokens attend to image features, so their outputs describe how the segmenter interprets the prompt. Our head then reads four of these outputs: both corner tokens, the token for the returned mask, and the IoU token used to score masks. We apply shared layer normalization to the four 256-dimensional vectors and concatenate them into $h$. An MLP $g$ with hidden layers of 512, 256 and 128 units and GELU activations~\cite{gelu} maps $h$ to a per-box offset $g(h)$.

\paragraph{Offsetting the corners.}

SAM encodes a box as two corner tokens. Each is the positional encoding of the corner plus a learned top-left or bottom-right embedding, and the decoder adds it again before each attention layer. Moving a side thus changes a corner token only by the difference between two positional encodings. Our head instead adds an offset $\Delta = \Delta_0 + g(h)$ to the two corner tokens, where $\Delta_0$ is a learned constant. The segmenter then decodes $P$ again with the corrected tokens into $M_2$, reusing the image features. The head adds 0.76M parameters and the segmenter stays frozen.

\paragraph{Training.}
We train the head on COCO~\cite{coco} with the generated boxes of \cref{sec:calibrated}, using 32 images per step and 32 boxes per image. The frozen segmenter encodes each image and decodes every box twice, first to obtain the tokens and then with the predicted offset. We train the second-pass logits with binary cross-entropy and Dice losses for 12{,}000 steps with AdamW~\cite{adamw} and an exponential moving average of the head weights, which takes approximately 1.8 hours on one H100 GPU.

\subsection{Comparison with robust methods}
\label{sec:benchmark}

\begin{table}[t]
\centering
\footnotesize
\setlength{\tabcolsep}{3pt}
\begin{tabular}{@{}lccccc@{}}
\toprule
 & \multicolumn{2}{c}{Human boxes} & VLM & Perfect & Human \\
\cmidrule(lr){2-3}
 & all & trunc. & boxes & box & harm \\
\midrule
SAM~2.1-B+ & 76.83 & 60.88 & 77.32 & 79.44 & -- \\
Constant offset & 79.37 & 68.82 & 77.79 & 78.92 & 11.61 \\
Side moves & 78.48 & 68.00 & 77.97 & 79.16 & \textbf{4.50} \\
Constant + side moves & \textbf{80.15} & 69.86 & 78.23 & 79.34 & 7.90 \\
Per-box, full generator (ours) & \textbf{80.15} & 70.50 & \textbf{78.89} & 80.49 & 9.41 \\
Per-box, noisy boxes & 79.78 & \textbf{71.25} & 78.70 & \textbf{80.67} & 11.32 \\
Stable-SAM (COCO) & 78.65 & 69.79 & 77.71 & 78.65 & 14.20 \\
\bottomrule
\end{tabular}

\caption{\textbf{What each part contributes.} Mask IoU in points, as means over the 10 BREPS sets for human boxes and on COCO val otherwise. Harm: share of the adequate masks of human boxes that a row lowers by more than 5 points (\cref{sec:benchmark}). Side moves: the head moves the box sides, not the corner tokens. Means over three seeds, with SDs of at most 0.24 points and 0.56 for harm.}
\label{tab:ablation}
\end{table}

\paragraph{Segmenters and baselines.}

\Cref{tab:benchmark} compares our correction on SAM~2.1-B+~\cite{sam2} against robust training, mask refinement~\cite{phoenix,samrefiner}, larger segmenters and training-free alternatives. We reimplement Stable-SAM~\cite{stablesam} and RoBox-SAM~\cite{robox} on SAM~2.1-B+ to match our backbone. Stable-SAM~(paper) follows its HQSeg-44K recipe~\cite{hqsam}, while Stable-SAM~(COCO) uses its original noise on our COCO images, or our generated boxes in the row below it. RoBox-SAM~(paper) retains its modules, losses, and schedule but uses COCO because some medical training data are private. Two second passes use the first mask as a mask prompt or decode the smallest box enclosing the prompt and the first mask, similar to the PerSAM cascade~\cite{persam}. Sec.~D of the supplement details all baselines. As \cref{sec:c3} predicts, trained methods and refiners gain far more on noisy than on human boxes, so we prioritize real prompts.

\paragraph{Performance on real prompts.}
Over three training seeds, our correction improves human boxes by 3.32 points over SAM~2.1-B+ and by 1.49 over Stable-SAM~(COCO) (\cref{tab:benchmark}). It stays more than one point ahead when Stable-SAM~(COCO) is retrained on our generated boxes. On truncating human boxes, our correction raises mask IoU from 60.9 to 70.5, although its lead over Stable-SAM~(COCO) is small, 0.71 points. Stable-SAM~(paper) is better on truncating VLM boxes, 63.7 against 61.1, and our correction is 0.2 points below SAM~2.1-B+ on tight ones. Yet our method has the highest mean mask IoU over human and over VLM boxes. On COCO val, it also gains 1.7 points with four detectors, three of them unseen by the generator, against 0.6 for Stable-SAM~(COCO). The full tables per dataset and prompter are in Sec.~E of the supplement.

We also measure preservation directly. We call a mask adequate when SAM~2.1-B+ reaches at least 50 points on the box, and harmed when a method lowers it by more than 5 points. Our correction harms 9.4\% of the adequate masks of human boxes, against 14.2\% for Stable-SAM~(COCO). It also improves perfect boxes on average.

\paragraph{Where the gains come from.}
Since real prompts rarely truncate, we ask which boxes carry this gain. Truncating boxes account for only 13\% of BREPS human boxes, yet they contribute 1.05 points [0.89, 1.20], about one third of our gain of 3.3 points. The remaining 2.3 points come from boxes that contain the object. On natural images, the mask extends beyond the cut sides of truncating boxes but barely beyond the others. On tight and loose boxes, it stays largely inside the box. Our correction thus extends the mask mainly where the box cuts the object.

\subsection{What each part contributes}
\label{sec:ablation}

We ablate our method in \cref{tab:ablation} by varying one part of the correction at a time. The constant offset $\Delta_0$ alone gives about three quarters of our gain on human boxes, almost all of it on natural images. However, this constant also lowers perfect boxes and harms 11.6\% of adequate masks, against 9.4\% for our correction. The per-box offset $g(h)$ reduces this harm and adds 1.1 points on COCO VLM boxes and 1.6 on perfect boxes. On the medical sets, the constant alone gains nothing on human boxes, and our whole gain comes from the per-box offset. On truncating human boxes of natural images, it adds 2.3 points over the constant. We then replace $g(h)$ with a move of each box side. This variant matches our correction on human boxes with less harm, yet it stays behind on COCO VLM and perfect boxes. The constant thus gives most of the gain on natural human boxes, whereas the per-box offset extends it to medical, VLM and perfect boxes.

Finally, we change only the training boxes. With the noisy boxes of Stable-SAM, our head gains more on truncating human boxes but harms 11.3\% of adequate masks. Noisy boxes thus favor repairing cuts over preserving good masks.

\section{Discussion}
\label{sec:discussion}

\paragraph{Evaluating box robustness.}
At the same box IoU, extra background costs the segmenter much less than a cut, and in our matched comparison box type closes more of the gain gap between noisy and human boxes than box IoU does. We therefore recommend that benchmarks report overall performance on real prompts, the share of each box type, the distribution of cut depths, results per box type, and the share of adequate masks that a method harms. A calibrated benchmark can complement real prompts when they are unavailable, as long as the training boxes of each method are stated, since every synthetic benchmark favors models trained on its own boxes.

\paragraph{Limits of our evidence.}
Every segmenter we test descends from SAM, so our results may not hold for other foundation models. The matched comparison covers a box IoU of 0.5 to 0.7, and the gap that remains may reflect geometry that we do not match, such as which side is cut. We also count every cut as an error. Yet in some specific domains, such as medical imaging, a human or an automatic prompter may leave part of an object out on purpose. Some objects can also be detected and boxed at several scales, such as a head or the entire person. In these cases, only the prompter knows whether the box is an error, so correcting the cut may be inappropriate.

\paragraph{Remaining failures.}
Much of the remaining failure lies in deep cuts. Pooled over boxes, those that cut off more than 40\% of the object are fewer than a tenth of the truncating boxes, but they hold more than half of the remaining gap to the oracle correction on all human boxes and 44\% on VLM boxes. This extent may have to come from the prompter, for example a VLM that checks its box against the returned mask or a detector trained for the segmenter~\cite{bloinst,sam3,samveteran}.

\section{Conclusion}
\label{sec:conclusion}
In this work, we study how the errors of a box prompt affect promptable segmentation. We find that box IoU, the usual measure of these errors, misses whether the box cuts the object, and we show that a cut is what breaks the segmenter, even at high box IoU. Looking at real prompts from humans, VLMs and detectors on natural images, we observe that they cut the object far less often than the noisy boxes commonly used to train and evaluate robust methods. These methods thus gain much less on real prompts than on noisy boxes, and their ranking can change. Following these observations, we fit a box generator on real boxes and use it to benchmark robust methods. On the configurations we test, it ranks them closer to human boxes than noisy boxes do. We then use this generator to train a small head that corrects the box embedding of a frozen SAM. This head raises the mask IoU of human boxes from 76.8 to 80.1 and of truncating ones from 60.9 to 70.5, at 1.07 times the FLOPs of SAM~2.1. We recommend that benchmarks report the box types of their prompts and the damage to good masks. Much of the remaining failure lies in deep cuts, which may have to be fixed by the prompter.

\section*{LLM Usage Statement}
We used LLM-based coding agents (Claude Code and Codex) to help write and debug the code, draft the figures, and launch and monitor experiments. We also used them to search for and summarize related work, and to edit the text for grammar, clarity and length. The authors designed the study, reviewed the code, checked every result, statement and citation in the paper, and take full responsibility for its content.


{\small
\begin{thebibliography}{97}
\providecommand{\natexlab}[1]{#1}
\providecommand{\url}[1]{\texttt{#1}}
\expandafter\ifx\csname urlstyle\endcsname\relax
  \providecommand{\doi}[1]{doi: #1}\else
  \providecommand{\doi}{doi: \begingroup \urlstyle{rm}\Url}\fi

\bibitem[Al-Dhabyani et~al.(2020)Al-Dhabyani, Gomaa, Khaled, and Fahmy]{buid}
Walid Al-Dhabyani, Mohammed Gomaa, Hussien Khaled, and Aly Fahmy.
\newblock Dataset of breast ultrasound images.
\newblock \emph{Data in Brief}, 28:\penalty0 104863, 2020.

\bibitem[{Anthropic}(2026)]{sonnet55}
{Anthropic}.
\newblock {Claude Sonnet 5.5} system card, 2026.
\newblock Dated 28 September 2026. API model \texttt{claude-sonnet-5-5} (a
  pinned snapshot), queried on 21 October 2026.

\bibitem[Antonov et~al.(2024)Antonov, Moskalenko, Shepelev, Krapukhin, Soshin,
  Konushin, and Shakhuro]{rclicks}
Anton Antonov, Andrey Moskalenko, Denis Shepelev, Alexander Krapukhin,
  Konstantin Soshin, Anton Konushin, and Vlad Shakhuro.
\newblock {RClicks}: Realistic click simulation for benchmarking interactive
  segmentation.
\newblock In \emph{Advances in Neural Information Processing Systems}, 2024.

\bibitem[Arbel{\'a}ez et~al.(2011)Arbel{\'a}ez, Maire, Fowlkes, and
  Malik]{berkeley}
Pablo Arbel{\'a}ez, Michael Maire, Charless Fowlkes, and Jitendra Malik.
\newblock Contour detection and hierarchical image segmentation.
\newblock \emph{IEEE Transactions on Pattern Analysis and Machine
  Intelligence}, 33\penalty0 (5):\penalty0 898--916, 2011.

\bibitem[Bai et~al.(2025)Bai, Cai, Chen, Chen, Chen, Cheng, Deng, Ding, Gao,
  Ge, Ge, Guo, Huang, Huang, Huang, Hui, Jiang, Li, Li, Li, Li, Lin, Lin, Liu,
  Liu, Liu, Liu, Liu, Liu, Lu, Luo, Lv, Men, Meng, Ren, Ren, Song, Sun, Tang,
  Tu, Wan, Wang, Wang, Wang, Wang, Xie, Xu, Xu, Xu, Yang, Yang, Yang, Yang, Yu,
  Zhang, Zhang, Zhang, Zheng, Zhong, Zhou, Zhou, Zhou, Zhu, and Zhu]{qwen3vl}
Shuai Bai, Yuxuan Cai, Ruizhe Chen, Keqin Chen, Xionghui Chen, Zesen Cheng,
  Lianghao Deng, Wei Ding, Chang Gao, Chunjiang Ge, Wenbin Ge, Zhifang Guo,
  Qidong Huang, Jie Huang, Fei Huang, Binyuan Hui, Shutong Jiang, Zhaohai Li,
  Mingsheng Li, Mei Li, Kaixin Li, Zicheng Lin, Junyang Lin, Xuejing Liu,
  Jiawei Liu, Chenglong Liu, Yang Liu, Dayiheng Liu, Shixuan Liu, Dunjie Lu,
  Ruilin Luo, Chenxu Lv, Rui Men, Lingchen Meng, Xuancheng Ren, Xingzhang Ren,
  Sibo Song, Yuchong Sun, Jun Tang, Jianhong Tu, Jianqiang Wan, Peng Wang,
  Pengfei Wang, Qiuyue Wang, Yuxuan Wang, Tianbao Xie, Yiheng Xu, Haiyang Xu,
  Jin Xu, Zhibo Yang, Mingkun Yang, Jianxin Yang, An Yang, Bowen Yu, Fei Zhang,
  Hang Zhang, Xi Zhang, Bo Zheng, Humen Zhong, Jingren Zhou, Fan Zhou, Jing
  Zhou, Yuanzhi Zhu, and Ke Zhu.
\newblock {Qwen3-VL} technical report.
\newblock \emph{arXiv preprint arXiv:2511.21631}, 2025.

\bibitem[Benenson et~al.(2019)Benenson, Popov, and Ferrari]{benenson2019large}
Rodrigo Benenson, Stefan Popov, and Vittorio Ferrari.
\newblock Large-scale interactive object segmentation with human annotators.
\newblock In \emph{Proceedings of the IEEE/CVF Conference on Computer Vision
  and Pattern Recognition (CVPR)}, pages 11692--11701, 2019.

\bibitem[Bernard et~al.(2018)Bernard, Lalande, Zotti, Cervenansky, Yang, Heng,
  Cetin, Lekadir, Camara, Ballester, Sanroma, Napel, Petersen, Tziritas,
  Grinias, Khened, Varghese, Krishnamurthi, Roh{\'{e}}, Pennec, Sermesant,
  Isensee, J{\"{a}}ger, Maier{-}Hein, Full, Wolf, Engelhardt, Baumgartner,
  Koch, Wolterink, Isgum, Jang, Hong, Patravali, Jain, Humbert, and
  Jodoin]{acdc}
Olivier Bernard, Alain Lalande, Cl{\'{e}}ment Zotti, Frederic Cervenansky, Xin
  Yang, Pheng{-}Ann Heng, Irem Cetin, Karim Lekadir, Oscar Camara, Miguel
  {\'{A}}ngel~Gonz{\'{a}}lez Ballester, Gerard Sanroma, Sandy Napel, Steffen~E.
  Petersen, Georgios Tziritas, Elias Grinias, Mahendra Khened, Alex Varghese,
  Ganapathy Krishnamurthi, Marc{-}Michel Roh{\'{e}}, Xavier Pennec, Maxime
  Sermesant, Fabian Isensee, Paul J{\"{a}}ger, Klaus~H. Maier{-}Hein, Peter~M.
  Full, Ivo Wolf, Sandy Engelhardt, Christian~F. Baumgartner, Lisa~M. Koch,
  Jelmer~M. Wolterink, Ivana Isgum, Yeonggul Jang, Yoonmi Hong, Jay Patravali,
  Shubham Jain, Olivier Humbert, and Pierre{-}Marc Jodoin.
\newblock Deep learning techniques for automatic {MRI} cardiac multi-structures
  segmentation and diagnosis: Is the problem solved?
\newblock \emph{{IEEE} Transactions on Medical Imaging}, 37\penalty0
  (11):\penalty0 2514--2525, 2018.

\bibitem[Carion et~al.(2026)Carion, Gustafson, Hu, Debnath, Hu, Coll{-}Vinent,
  Ryali, Alwala, Khedr, Huang, Lei, Ma, Guo, Kalla, Marks, Greer, Wang, Sun,
  R{\"{a}}dle, Afouras, Mavroudi, Xu, Wu, Zhou, Momeni, Hazra, Ding, Vaze,
  Porcher, Li, Li, Kamath, Cheng, Doll{\'{a}}r, Ravi, Saenko, Zhang, and
  Feichtenhofer]{sam3}
Nicolas Carion, Laura Gustafson, Yuan{-}Ting Hu, Shoubhik Debnath, Ronghang Hu,
  Didac~Suris Coll{-}Vinent, Chaitanya Ryali, Kalyan~Vasudev Alwala, Haitham
  Khedr, Andrew Huang, Jie Lei, Tengyu Ma, Baishan Guo, Arpit Kalla, Markus
  Marks, Joseph Greer, Meng Wang, Peize Sun, Roman R{\"{a}}dle, Triantafyllos
  Afouras, Effrosyni Mavroudi, Katherine Xu, Tsung{-}Han Wu, Yu Zhou, Liliane
  Momeni, Rishi Hazra, Shuangrui Ding, Sagar Vaze, Francois Porcher, Feng Li,
  Siyuan Li, Aishwarya Kamath, Ho~Kei Cheng, Piotr Doll{\'{a}}r, Nikhila Ravi,
  Kate Saenko, Pengchuan Zhang, and Christoph Feichtenhofer.
\newblock {SAM} 3: Segment anything with concepts.
\newblock In \emph{The Fourteenth International Conference on Learning
  Representations, {ICLR} 2026, Rio de Janeiro, Brazil, April 23-27, 2026},
  2026.

\bibitem[Chen et~al.(2025)Chen, Luo, Qin, Liu, Liu, Lee, Yan, and
  Li]{chen2025tta}
Kecheng Chen, Xinyu Luo, Tiexin Qin, Jie Liu, Hui Liu, Victor Ho~Fun Lee, Hong
  Yan, and Haoliang Li.
\newblock Test-time adaptation for foundation medical segmentation model
  without parametric updates.
\newblock In \emph{Proceedings of the {IEEE/CVF} International Conference on
  Computer Vision ({ICCV})}, pages 20075--20084, 2025.

\bibitem[Chen et~al.(2022)Chen, Zhao, Zhang, Duan, Qi, and Zhao]{focalclick}
Xi Chen, Zhiyan Zhao, Yilei Zhang, Manni Duan, Donglian Qi, and Hengshuang
  Zhao.
\newblock {FocalClick}: Towards practical interactive image segmentation.
\newblock In \emph{Proceedings of the IEEE/CVF Conference on Computer Vision
  and Pattern Recognition (CVPR)}, pages 1290--1299, 2022.

\bibitem[Chen et~al.(2024)Chen, Li, Sun, Wang, and Chen]{sam4mllm}
Yi{-}Chia Chen, Wei{-}Hua Li, Cheng Sun, Yu{-}Chiang~Frank Wang, and Chu{-}Song
  Chen.
\newblock {SAM4MLLM:} enhance multi-modal large language model for referring
  expression segmentation.
\newblock In \emph{Computer Vision - {ECCV} 2024 - 18th European Conference,
  Milan, Italy, September 29-October 4, 2024, Proceedings, Part {LXXXI}}, pages
  323--340. Springer, 2024.

\bibitem[Cheng et~al.(2021)Cheng, Girshick, Doll{\'a}r, Berg, and
  Kirillov]{boundaryiou}
Bowen Cheng, Ross Girshick, Piotr Doll{\'a}r, Alexander~C. Berg, and Alexander
  Kirillov.
\newblock Boundary {IoU}: Improving object-centric image segmentation
  evaluation.
\newblock In \emph{Proceedings of the {IEEE/CVF} Conference on Computer Vision
  and Pattern Recognition ({CVPR})}, pages 15329--15337, 2021.

\bibitem[Cheng et~al.(2023)Cheng, Ye, Deng, Chen, Li, Wang, Su, Huang, Chen,
  Jiang, Sun, He, Zhang, Zhu, and Qiao]{sammed2d}
Junlong Cheng, Jin Ye, Zhongying Deng, Jianpin Chen, Tianbin Li, Haoyu Wang,
  Yanzhou Su, Ziyan Huang, Jilong Chen, Lei Jiang, Hui Sun, Junjun He, Shaoting
  Zhang, Min Zhu, and Yu Qiao.
\newblock {SAM-Med2D}.
\newblock \emph{arXiv preprint arXiv:2308.16184}, 2023.

\bibitem[Dai et~al.(2023)Dai, Ma, Yan, Liu, Shi, Li, Shu, Wei, Zhao, Wu, Zeng,
  Zhu, Liu, Li, Sun, Zhang, Liu, and Li]{samaug}
Haixing Dai, Chong Ma, Zhiling Yan, Zhengliang Liu, Enze Shi, Yiwei Li, Peng
  Shu, Xiaozheng Wei, Lin Zhao, Zihao Wu, Fang Zeng, Dajiang Zhu, Wei Liu,
  Quanzheng Li, Lichao Sun, Shu Zhang, Tianming Liu, and Xiang Li.
\newblock {SAMAug}: Point prompt augmentation for segment anything model.
\newblock \emph{arXiv preprint arXiv:2307.01187}, 2023.

\bibitem[Deng et~al.(2023)Deng, Zou, Ren, Wang, Yuan, Ying, and Fu]{samu}
Guoyao Deng, Ke Zou, Kai Ren, Meng Wang, Xuedong Yuan, Sancong Ying, and Huazhu
  Fu.
\newblock {SAM-U}: Multi-box prompts triggered uncertainty estimation for
  reliable {SAM} in medical image.
\newblock In \emph{Medical Image Computing and Computer Assisted Intervention
  -- MICCAI 2023 Workshops}, pages 368--377. Springer, 2023.

\bibitem[Du et~al.(2026)Du, Li, Fan, Zhang, Pan, and Zhang]{samveteran}
Tianyuan Du, Haopeng Li, Zhen Fan, Jiarui Zhang, Panwang Pan, and Yang Zhang.
\newblock {SAM-Veteran}: An {MLLM}-based human-like {SAM} agent for reasoning
  segmentation.
\newblock In \emph{International Conference on Learning Representations
  (ICLR)}, 2026.

\bibitem[Everingham et~al.(2010)Everingham, Van~Gool, Williams, Winn, and
  Zisserman]{pascalvoc}
Mark Everingham, Luc Van~Gool, Christopher K.~I. Williams, John Winn, and
  Andrew Zisserman.
\newblock The {PASCAL} visual object classes ({VOC}) challenge.
\newblock \emph{International Journal of Computer Vision}, 88\penalty0
  (2):\penalty0 303--338, 2010.

\bibitem[Fan et~al.(2025)Fan, Tao, Ke, Ye, Zhang, Wan, Tai, and
  Tang]{stablesam}
Qi Fan, Xin Tao, Lei Ke, Mingqiao Ye, Di Zhang, Pengfei Wan, Yu{-}Wing Tai, and
  Chi{-}Keung Tang.
\newblock Stable segment anything model.
\newblock In \emph{The Thirteenth International Conference on Learning
  Representations, {ICLR} 2025, Singapore, April 24-28, 2025}. OpenReview.net,
  2025.

\bibitem[Fang et~al.(2021)Fang, Liao, Wang, Fang, Qi, Wu, Niu, and Liu]{yolos}
Yuxin Fang, Bencheng Liao, Xinggang Wang, Jiemin Fang, Jiyang Qi, Rui Wu,
  Jianwei Niu, and Wenyu Liu.
\newblock You only look at one sequence: Rethinking transformer in vision
  through object detection.
\newblock In \emph{Advances in Neural Information Processing Systems}, pages
  26183--26197, 2021.

\bibitem[Gamper et~al.(2019)Gamper, Koohbanani, Benet, Khuram, and
  Rajpoot]{pannuke}
Jevgenij Gamper, Navid~Alemi Koohbanani, Ksenija Benet, Ali Khuram, and Nasir
  Rajpoot.
\newblock {PanNuke}: An open pan-cancer histology dataset for nuclei instance
  segmentation and classification.
\newblock In \emph{European Congress on Digital Pathology (ECDP)}, pages
  11--19. Springer, 2019.

\bibitem[He et~al.(2025)He, Li, Zhang, Yang, Pang, Tang, Fang, Zhang, Kong, Li,
  and Farsiu]{he2025concealed}
Chunming He, Kai Li, Yachao Zhang, Ziyun Yang, Youwei Pang, Longxiang Tang,
  Chengyu Fang, Yulun Zhang, Linghe Kong, Xiu Li, and Sina Farsiu.
\newblock Segment concealed objects with incomplete supervision.
\newblock \emph{IEEE Transactions on Pattern Analysis and Machine
  Intelligence}, 47\penalty0 (9):\penalty0 7832--7851, 2025.

\bibitem[Hendrycks and Gimpel(2016)]{gelu}
Dan Hendrycks and Kevin Gimpel.
\newblock Gaussian error linear units ({GELUs}).
\newblock \emph{arXiv preprint arXiv:1606.08415}, 2016.

\bibitem[Hong et~al.(2020)Hong, Fulton, and Sattar]{trashcan}
Jungseok Hong, Michael Fulton, and Junaed Sattar.
\newblock {TrashCan}: A semantically-segmented dataset towards visual detection
  of marine debris.
\newblock \emph{arXiv preprint arXiv:2007.08097}, 2020.

\bibitem[Huang et~al.(2024{\natexlab{a}})Huang, Jiang, Zhang, Qiu, Lu, Lu, and
  Xing]{ssprompt}
Jiaxing Huang, Kai Jiang, Jingyi Zhang, Han Qiu, Lewei Lu, Shijian Lu, and Eric
  Xing.
\newblock Learning to prompt segment anything models.
\newblock \emph{arXiv preprint arXiv:2401.04651}, 2024{\natexlab{a}}.

\bibitem[Huang et~al.(2025)Huang, Xu, Zhou, Liu, Xiao, Ou, Ji, Li, and
  Yuan]{samr1}
Jiaqi Huang, Zunnan Xu, Jun Zhou, Ting Liu, Yicheng Xiao, Mingwen Ou, Bowen Ji,
  Xiu Li, and Kehong Yuan.
\newblock {SAM-R1}: Leveraging {SAM} for reward feedback in multimodal
  segmentation via reinforcement learning.
\newblock In \emph{Advances in Neural Information Processing Systems
  (NeurIPS)}, 2025.

\bibitem[Huang et~al.(2024{\natexlab{b}})Huang, Yang, Liu, Zhou, Chang, Zhou,
  Chen, Yu, Chen, Chen, Liu, Chi, Hu, Yue, Li, Grau, Fan, Dong, and
  Ni]{huang2024sam}
Yuhao Huang, Xin Yang, Lian Liu, Han Zhou, Ao Chang, Xinrui Zhou, Rusi Chen,
  Junxuan Yu, Jiongquan Chen, Chaoyu Chen, Sijing Liu, Haozhe Chi, Xindi Hu,
  Kejuan Yue, Lei Li, Vicente Grau, Deng-Ping Fan, Fajin Dong, and Dong Ni.
\newblock Segment anything model for medical images?
\newblock \emph{Medical Image Analysis}, 92:\penalty0 103061,
  2024{\natexlab{b}}.

\bibitem[Huang et~al.(2024{\natexlab{c}})Huang, Yang, Zhou, Cao, Dou, Dong, and
  Ni]{robox}
Yuhao Huang, Xin Yang, Han Zhou, Yan Cao, Haoran Dou, Fajin Dong, and Dong Ni.
\newblock Robust box prompt based {SAM} for medical image segmentation.
\newblock In \emph{Machine Learning in Medical Imaging - 15th International
  Workshop, {MLMI} 2024, Held in Conjunction with {MICCAI} 2024, Marrakesh,
  Morocco, October 6, 2024, Proceedings, Part {II}}, pages 1--11. Springer,
  2024{\natexlab{c}}.

\bibitem[Jang and Kim(2019)]{brs}
Won-Dong Jang and Chang-Su Kim.
\newblock Interactive image segmentation via backpropagating refinement scheme.
\newblock In \emph{Proceedings of the IEEE/CVF Conference on Computer Vision
  and Pattern Recognition (CVPR)}, pages 5292--5301, 2019.

\bibitem[Jiang et~al.(2026)Jiang, Huo, Chen, Xiong, Zeng, Chen, Ren, Yu, and
  Zhang]{rexomni}
Qing Jiang, Junan Huo, Xingyu Chen, Yuda Xiong, Zhaoyang Zeng, Yihao Chen,
  Tianhe Ren, Junzhi Yu, and Lei Zhang.
\newblock Detect anything via next point prediction.
\newblock In \emph{{IEEE/CVF} Conference on Computer Vision and Pattern
  Recognition, {CVPR} 2026, Denver, CO, USA, June 3-7, 2026}, pages
  25472--25483. Computer Vision Foundation, 2026.

\bibitem[Karatzas et~al.(2013)Karatzas, Shafait, Uchida, Iwamura, {Gomez i
  Bigorda}, {Robles Mestre}, Mas, {Fernandez Mota}, {Almaz{\`a}n Almaz{\`a}n},
  and {de las Heras}]{icdar2013}
Dimosthenis Karatzas, Faisal Shafait, Seiichi Uchida, Masakazu Iwamura, Lluis
  {Gomez i Bigorda}, Sergi {Robles Mestre}, Joan Mas, David {Fernandez Mota},
  Jon {Almaz{\`a}n Almaz{\`a}n}, and Lluis~Pere {de las Heras}.
\newblock {ICDAR} 2013 robust reading competition.
\newblock In \emph{2013 12th International Conference on Document Analysis and
  Recognition ({ICDAR})}, pages 1484--1493, 2013.

\bibitem[Ke et~al.(2023)Ke, Ye, Danelljan, Liu, Tai, Tang, and Yu]{hqsam}
Lei Ke, Mingqiao Ye, Martin Danelljan, Yifan Liu, Yu-Wing Tai, Chi-Keung Tang,
  and Fisher Yu.
\newblock Segment anything in high quality.
\newblock In \emph{Advances in Neural Information Processing Systems}, 2023.

\bibitem[Kim and Hwang(2026)]{phoenix}
Beomyoung Kim and Sung~Ju Hwang.
\newblock Learning from adversity: Semantic-aware mask refinement through
  adversarial perturbation.
\newblock In \emph{Computer Vision -- {ECCV} 2026}, pages 75--92. Springer,
  2026.

\bibitem[Kirillov et~al.(2023)Kirillov, Mintun, Ravi, Mao, Rolland, Gustafson,
  Xiao, Whitehead, Berg, Lo, Doll{\'a}r, and Girshick]{sam}
Alexander Kirillov, Eric Mintun, Nikhila Ravi, Hanzi Mao, Chloe Rolland, Laura
  Gustafson, Tete Xiao, Spencer Whitehead, Alexander~C. Berg, Wan-Yen Lo, Piotr
  Doll{\'a}r, and Ross Girshick.
\newblock Segment anything.
\newblock In \emph{Proceedings of the IEEE/CVF International Conference on
  Computer Vision}, pages 4015--4026, 2023.

\bibitem[Lazo et~al.(2026)Lazo, Liu, Hallqvist, Johansson, Johnsson, Andersson,
  Alv{\'e}n, and H{\"a}ggstr{\"o}m]{lazo2026prompt}
Jorge~F. Lazo, Xixi Liu, Andreas Hallqvist, Mikael Johansson, {\AA}se Johnsson,
  Jonas~S. Andersson, Jennifer Alv{\'e}n, and Ida H{\"a}ggstr{\"o}m.
\newblock What matters is the prompt: Prompt sensitivity and prompt generation
  in foundation models for lung nodule segmentation.
\newblock \emph{arXiv preprint arXiv:2608.16832}, 2026.

\bibitem[Lempitsky et~al.(2009)Lempitsky, Kohli, Rother, and
  Sharp]{lempitsky2009boxprior}
Victor Lempitsky, Pushmeet Kohli, Carsten Rother, and Toby Sharp.
\newblock Image segmentation with a bounding box prior.
\newblock In \emph{Proceedings of the {IEEE} International Conference on
  Computer Vision ({ICCV})}, pages 277--284, 2009.

\bibitem[Li et~al.(2025{\natexlab{a}})Li, Yuan, and Tan]{li2025medsam}
Boyi Li, Ye Yuan, and Wenjun Tan.
\newblock Optimization of {MedSAM} model based on bounding box adaptive
  perturbation algorithm.
\newblock In \emph{Advanced Intelligent Computing Technology and Applications
  (ICIC 2025)}, pages 13--24. Springer, 2025{\natexlab{a}}.

\bibitem[Li et~al.(2025{\natexlab{b}})Li, Gu, Zhang, Liu, Tan, Zhu, Zhou, Chen,
  and Zhou]{ppboost}
Xuchen Li, Hengrui Gu, Mohan Zhang, Qin Liu, Zhen Tan, Xinyuan Zhu, Huixue
  Zhou, Tianlong Chen, and Kaixiong Zhou.
\newblock {PPBoost}: Progressive prompt boosting for text-driven medical image
  segmentation.
\newblock \emph{arXiv preprint arXiv:2511.21984}, 2025{\natexlab{b}}.

\bibitem[Liew et~al.(2021)Liew, Cohen, Price, Mai, and Feng]{thinobject}
Jun~Hao Liew, Scott Cohen, Brian Price, Long Mai, and Jiashi Feng.
\newblock Deep interactive thin object selection.
\newblock In \emph{Proceedings of the IEEE/CVF Winter Conference on
  Applications of Computer Vision (WACV)}, pages 305--314, 2021.

\bibitem[Lin et~al.(2014)Lin, Maire, Belongie, Hays, Perona, Ramanan,
  Doll{\'a}r, and Zitnick]{coco}
Tsung-Yi Lin, Michael Maire, Serge Belongie, James Hays, Pietro Perona, Deva
  Ramanan, Piotr Doll{\'a}r, and C.~Lawrence Zitnick.
\newblock Microsoft {COCO}: Common objects in context.
\newblock In \emph{European Conference on Computer Vision}, pages 740--755,
  2014.

\bibitem[Lin et~al.(2017)Lin, Goyal, Girshick, He, and Doll{\'a}r]{retinanet}
Tsung-Yi Lin, Priya Goyal, Ross Girshick, Kaiming He, and Piotr Doll{\'a}r.
\newblock Focal loss for dense object detection.
\newblock In \emph{Proceedings of the IEEE International Conference on Computer
  Vision}, pages 2999--3007, 2017.

\bibitem[Lin et~al.(2025)Lin, Li, Shao, Yang, Zhao, He, Luo, and
  Zhang]{samrefiner}
Yuqi Lin, Hengjia Li, Wenqi Shao, Zheng Yang, Jun Zhao, Xiaofei He, Ping Luo,
  and Kaipeng Zhang.
\newblock Samrefiner: Taming segment anything model for universal mask
  refinement.
\newblock In \emph{The Thirteenth International Conference on Learning
  Representations, {ICLR} 2025, Singapore, April 24-28, 2025}. OpenReview.net,
  2025.

\bibitem[Liu et~al.(2026{\natexlab{a}})Liu, Li, Xiang, and Zhang]{srprnet}
Lufei Liu, Guojie Li, Suncheng Xiang, and Fan Zhang.
\newblock {SRPR-Net}: Semantic and relational prompt refinement for automated
  {SAM}-based instance segmentation.
\newblock \emph{arXiv preprint arXiv:2609.24226}, 2026{\natexlab{a}}.

\bibitem[Liu et~al.(2023)Liu, Xu, Bertasius, and Niethammer]{simpleclick}
Qin Liu, Zhenlin Xu, Gedas Bertasius, and Marc Niethammer.
\newblock {SimpleClick}: Interactive image segmentation with simple vision
  transformers.
\newblock In \emph{Proceedings of the IEEE/CVF International Conference on
  Computer Vision (ICCV)}, pages 22233--22243, 2023.

\bibitem[Liu et~al.(2024)Liu, Zeng, Ren, Li, Zhang, Yang, Jiang, Li, Yang, Su,
  Zhu, and Zhang]{groundingdino}
Shilong Liu, Zhaoyang Zeng, Tianhe Ren, Feng Li, Hao Zhang, Jie Yang, Qing
  Jiang, Chunyuan Li, Jianwei Yang, Hang Su, Jun Zhu, and Lei Zhang.
\newblock Grounding {DINO:} marrying {DINO} with grounded pre-training for
  open-set object detection.
\newblock In \emph{Computer Vision - {ECCV} 2024 - 18th European Conference,
  Milan, Italy, September 29-October 4, 2024, Proceedings, Part {XLVII}}, pages
  38--55. Springer, 2024.

\bibitem[Liu et~al.(2019)Liu, Jin, Xie, Luo, Zhang, and Xie]{tiou}
Yuliang Liu, Lianwen Jin, Zecheng Xie, Canjie Luo, Shuaitao Zhang, and Lele
  Xie.
\newblock Tightness-aware evaluation protocol for scene text detection.
\newblock In \emph{Proceedings of the {IEEE/CVF} Conference on Computer Vision
  and Pattern Recognition ({CVPR})}, pages 9604--9612, 2019.

\bibitem[Liu et~al.(2025)Liu, Peng, Zhong, Yue, Lu, Yu, and Jia]{segzero}
Yuqi Liu, Bohao Peng, Zhisheng Zhong, Zihao Yue, Fanbin Lu, Bei Yu, and Jiaya
  Jia.
\newblock {Seg-Zero}: Reasoning-chain guided segmentation via cognitive
  reinforcement.
\newblock \emph{arXiv preprint arXiv:2503.06520}, 2025.

\bibitem[Liu et~al.(2026{\natexlab{b}})Liu, Qu, Zhong, Peng, Liu, Yu, and
  Jia]{visionreasoner}
Yuqi Liu, Tianyuan Qu, Zhisheng Zhong, Bohao Peng, Shu Liu, Bei Yu, and Jiaya
  Jia.
\newblock {VisionReasoner}: Unified reasoning-integrated visual perception via
  reinforcement learning.
\newblock In \emph{International Conference on Learning Representations
  (ICLR)}, 2026{\natexlab{b}}.

\bibitem[Lopez{-}Paz and Oquab(2017)]{c2st}
David Lopez{-}Paz and Maxime Oquab.
\newblock Revisiting classifier two-sample tests.
\newblock In \emph{5th International Conference on Learning Representations,
  {ICLR} 2017, Toulon, France, April 24-26, 2017, Conference Track
  Proceedings}. OpenReview.net, 2017.

\bibitem[Loshchilov and Hutter(2019)]{adamw}
Ilya Loshchilov and Frank Hutter.
\newblock Decoupled weight decay regularization.
\newblock In \emph{International Conference on Learning Representations
  ({ICLR})}, 2019.

\bibitem[Ma et~al.(2024)Ma, He, Li, Han, You, and Wang]{medsam}
Jun Ma, Yuting He, Feifei Li, Lin Han, Chenyu You, and Bo Wang.
\newblock Segment anything in medical images.
\newblock \emph{Nature Communications}, 15:\penalty0 654, 2024.

\bibitem[Mahadevan et~al.(2018)Mahadevan, Voigtlaender, and
  Leibe]{mahadevan2018iterative}
Sabarinath Mahadevan, Paul Voigtlaender, and Bastian Leibe.
\newblock Iteratively trained interactive segmentation.
\newblock In \emph{British Machine Vision Conference (BMVC)}, 2018.

\bibitem[Maninis et~al.(2018)Maninis, Caelles, Pont-Tuset, and Van~Gool]{dextr}
Kevis-Kokitsi Maninis, Sergi Caelles, Jordi Pont-Tuset, and Luc Van~Gool.
\newblock Deep extreme cut: From extreme points to object segmentation.
\newblock In \emph{Proceedings of the IEEE/CVF Conference on Computer Vision
  and Pattern Recognition (CVPR)}, pages 616--625, 2018.

\bibitem[Mansilla et~al.(2016)Mansilla, Miranda, and Cappabianco]{coift}
Lucy A.~C. Mansilla, Paulo A.~V. Miranda, and Fabio A.~M. Cappabianco.
\newblock Oriented image foresting transform segmentation with connectivity
  constraints.
\newblock In \emph{Proceedings of the IEEE International Conference on Image
  Processing (ICIP)}, pages 2554--2558, 2016.

\bibitem[Martin et~al.(2025)Martin, Mulhem, and Chevallet]{martin2025melanoma}
Nicolas Martin, Philippe Mulhem, and Jean-Pierre Chevallet.
\newblock Melanoma segmentation with {SAM}-like models: Assessing the influence
  and limits of bounding box input.
\newblock In \emph{International Conference on Content-Based Multimedia
  Indexing ({CBMI})}, pages 1--7, 2025.

\bibitem[{Meta AI}(2026)]{sam31}
{Meta AI}.
\newblock {SAM 3.1}: Release notes.
\newblock SAM~3 code repository, 2026.
\newblock Released 27 March 2026. Method: Appendix~H of the SAM~3 paper
  (arXiv:2511.16719v2).

\bibitem[Moskalenko et~al.(2024)Moskalenko, Shakhuro, Vorontsova, Konushin,
  Antonov, Krapukhin, Shepelev, and Soshin]{tetris}
Andrey Moskalenko, Vlad Shakhuro, Anna Vorontsova, Anton Konushin, Anton
  Antonov, Alexander Krapukhin, Denis Shepelev, and Konstantin Soshin.
\newblock {TETRIS}: Towards exploring the robustness of interactive
  segmentation.
\newblock \emph{Proceedings of the AAAI Conference on Artificial Intelligence},
  38\penalty0 (5):\penalty0 4287--4295, 2024.

\bibitem[Moskalenko et~al.(2026)Moskalenko, Kuznetsov, Dudko, Iasakova,
  Boldyrev, Shepelev, Spiridonov, Kuznetsov, and Shakhuro]{breps}
Andrey Moskalenko, Danil Kuznetsov, Irina Dudko, Anastasiia Iasakova, Nikita
  Boldyrev, Denis Shepelev, Andrei Spiridonov, Andrey Kuznetsov, and Vlad
  Shakhuro.
\newblock {BREPS}: Bounding-box robustness evaluation of promptable
  segmentation.
\newblock \emph{Proceedings of the AAAI Conference on Artificial Intelligence},
  40\penalty0 (10):\penalty0 8107--8115, 2026.

\bibitem[{OpenAI}(2026)]{gpt6astra}
{OpenAI}.
\newblock {GPT-6 Astra} system card.
\newblock OpenAI Deployment Safety Hub, 2026.
\newblock Published 3 September 2026. API model \texttt{gpt-6-astra} (no dated
  snapshot is offered), queried on 16 October 2026.

\bibitem[Oualha et~al.(2026)Oualha, Fekih-Romdhane, Driss, Abdelkrim, Guizani,
  and Harigua-Souiai]{airleish}
Rafeh Oualha, Nesrine Fekih-Romdhane, Donia Driss, Yosser~Zina Abdelkrim, Ikram
  Guizani, and Emna Harigua-Souiai.
\newblock {AIR-LEISH}: A dataset of {Giemsa}-stained microscopy images for
  {AI}-based {Leishmania} amastigotes detection.
\newblock \emph{Scientific Data}, 13\penalty0 (1):\penalty0 328, 2026.

\bibitem[Papadopoulos et~al.(2017)Papadopoulos, Uijlings, Keller, and
  Ferrari]{extremeclicking}
Dim~P. Papadopoulos, Jasper R.~R. Uijlings, Frank Keller, and Vittorio Ferrari.
\newblock Extreme clicking for efficient object annotation.
\newblock In \emph{Proceedings of the IEEE International Conference on Computer
  Vision (ICCV)}, pages 4940--4949, 2017.

\bibitem[Perazzi et~al.(2016)Perazzi, Pont-Tuset, McWilliams, Van~Gool, Gross,
  and Sorkine-Hornung]{davis}
Federico Perazzi, Jordi Pont-Tuset, Brian McWilliams, Luc Van~Gool, Markus
  Gross, and Alexander Sorkine-Hornung.
\newblock A benchmark dataset and evaluation methodology for video object
  segmentation.
\newblock In \emph{Proceedings of the IEEE Conference on Computer Vision and
  Pattern Recognition}, pages 724--732, 2016.

\bibitem[Piater et~al.(2025)Piater, Barz, and Freytag]{ptsam}
Tristan Piater, Bj{\"o}rn Barz, and Alexander Freytag.
\newblock Prompt-tuning {SAM}: From generalist to specialist with only 2048
  parameters and 16 training images.
\newblock In \emph{Proceedings of the {IEEE/CVF} Conference on Computer Vision
  and Pattern Recognition Workshops ({CVPRW})}, pages 4727--4737, 2025.

\bibitem[Qin et~al.(2022)Qin, Dai, Hu, Fan, Shao, and Van~Gool]{dis}
Xuebin Qin, Hang Dai, Xiaobin Hu, Deng-Ping Fan, Ling Shao, and Luc Van~Gool.
\newblock Highly accurate dichotomous image segmentation.
\newblock In \emph{Computer Vision -- ECCV 2022}, pages 38--56. Springer, 2022.

\bibitem[Quesada et~al.(2024)Quesada, Fowler, Alotaibi, Prabhushankar, and
  AlRegib]{quesada2024benchmarking}
Jorge Quesada, Zoe Fowler, Mohammad Alotaibi, Mohit Prabhushankar, and Ghassan
  AlRegib.
\newblock Benchmarking human and automated prompting in the segment anything
  model.
\newblock In \emph{Proceedings of the {IEEE} International Conference on Big
  Data ({BigData})}, pages 1625--1634, 2024.

\bibitem[{Qwen Team}(2026)]{qwen38}
{Qwen Team}.
\newblock {Qwen3.8-Max}: A new bar for coding and cowork.
\newblock Blog post, 2026.
\newblock Weights: Qwen3.8-27B-FP8.

\bibitem[Rahman et~al.(2024)Rahman, Munir, Jha, Bagci, and Marculescu]{ppsam}
Md~Mostafijur Rahman, Mustafa Munir, Debesh Jha, Ulas Bagci, and Radu
  Marculescu.
\newblock {PP-SAM}: Perturbed prompts for robust adaption of segment anything
  model for polyp segmentation.
\newblock In \emph{Proceedings of the IEEE/CVF Conference on Computer Vision
  and Pattern Recognition Workshops}, pages 4989--4995, 2024.

\bibitem[Ravi et~al.(2025)Ravi, Gabeur, Hu, Hu, Ryali, Ma, Khedr, R{\"a}dle,
  Rolland, Gustafson, Mintun, Pan, Alwala, Carion, Wu, Girshick, Doll{\'a}r,
  and Feichtenhofer]{sam2}
Nikhila Ravi, Valentin Gabeur, Yuan-Ting Hu, Ronghang Hu, Chaitanya Ryali,
  Tengyu Ma, Haitham Khedr, Roman R{\"a}dle, Chloe Rolland, Laura Gustafson,
  Eric Mintun, Junting Pan, Kalyan~Vasudev Alwala, Nicolas Carion, Chao-Yuan
  Wu, Ross Girshick, Piotr Doll{\'a}r, and Christoph Feichtenhofer.
\newblock {SAM 2}: Segment anything in images and videos.
\newblock In \emph{International Conference on Learning Representations}, 2025.

\bibitem[Ren et~al.(2015)Ren, He, Girshick, and Sun]{fasterrcnn}
Shaoqing Ren, Kaiming He, Ross Girshick, and Jian Sun.
\newblock Faster {R-CNN}: Towards real-time object detection with region
  proposal networks.
\newblock In \emph{Advances in Neural Information Processing Systems}, 2015.

\bibitem[Ren et~al.(2024)Ren, Liu, Zeng, Lin, Li, Cao, Chen, Huang, Chen, Yan,
  Zeng, Zhang, Li, Yang, Li, Jiang, and Zhang]{groundedsam}
Tianhe Ren, Shilong Liu, Ailing Zeng, Jing Lin, Kunchang Li, He Cao, Jiayu
  Chen, Xinyu Huang, Yukang Chen, Feng Yan, Zhaoyang Zeng, Hao Zhang, Feng Li,
  Jie Yang, Hongyang Li, Qing Jiang, and Lei Zhang.
\newblock Grounded {SAM}: Assembling open-world models for diverse visual
  tasks.
\newblock \emph{arXiv preprint arXiv:2401.14159}, 2024.

\bibitem[Rezatofighi et~al.(2019)Rezatofighi, Tsoi, Gwak, Sadeghian, Reid, and
  Savarese]{giou}
Hamid Rezatofighi, Nathan Tsoi, JunYoung Gwak, Amir Sadeghian, Ian Reid, and
  Silvio Savarese.
\newblock Generalized intersection over union: A metric and a loss for bounding
  box regression.
\newblock In \emph{Proceedings of the {IEEE/CVF} Conference on Computer Vision
  and Pattern Recognition ({CVPR})}, pages 658--666, 2019.

\bibitem[Rother et~al.(2004)Rother, Kolmogorov, and Blake]{grabcut}
Carsten Rother, Vladimir Kolmogorov, and Andrew Blake.
\newblock {GrabCut}: Interactive foreground extraction using iterated graph
  cuts.
\newblock \emph{ACM Transactions on Graphics}, 23\penalty0 (3):\penalty0
  309--314, 2004.

\bibitem[Shaharabany et~al.(2023)Shaharabany, Dahan, Giryes, and Wolf]{autosam}
Tal Shaharabany, Aviad Dahan, Raja Giryes, and Lior Wolf.
\newblock {AutoSAM}: Adapting {SAM} to medical images by overloading the prompt
  encoder.
\newblock In \emph{British Machine Vision Conference (BMVC)}, 2023.

\bibitem[Sofiiuk et~al.(2020)Sofiiuk, Petrov, Barinova, and Konushin]{fbrs}
Konstantin Sofiiuk, Ilia Petrov, Olga Barinova, and Anton Konushin.
\newblock {f-BRS}: Rethinking backpropagating refinement for interactive
  segmentation.
\newblock In \emph{Proceedings of the IEEE/CVF Conference on Computer Vision
  and Pattern Recognition (CVPR)}, pages 8620--8629, 2020.

\bibitem[Sofiiuk et~al.(2022)Sofiiuk, Petrov, and Konushin]{ritm}
Konstantin Sofiiuk, Ilya~A. Petrov, and Anton Konushin.
\newblock Reviving iterative training with mask guidance for interactive
  segmentation.
\newblock In \emph{2022 {IEEE} International Conference on Image Processing,
  {ICIP} 2022, Bordeaux, France, 16-19 October 2022}, pages 3141--3145. {IEEE},
  2022.

\bibitem[Suchi et~al.(2019)Suchi, Patten, Fischinger, and Vincze]{ocid}
Markus Suchi, Timothy Patten, David Fischinger, and Markus Vincze.
\newblock {EasyLabel}: A semi-automatic pixel-wise object annotation tool for
  creating robotic {RGB-D} datasets.
\newblock In \emph{Proceedings of the IEEE International Conference on Robotics
  and Automation (ICRA)}, pages 6678--6684, 2019.

\bibitem[Tian et~al.(2019)Tian, Shen, Chen, and He]{fcos}
Zhi Tian, Chunhua Shen, Hao Chen, and Tong He.
\newblock {FCOS}: Fully convolutional one-stage object detection.
\newblock In \emph{Proceedings of the IEEE/CVF International Conference on
  Computer Vision}, pages 9626--9635, 2019.

\bibitem[Wahd et~al.(2025)Wahd, Felfeliyan, Zhou, Ghosh, McArthur, Zhang,
  Jaremko, and Hareendranathan]{sam2rad}
Assefa~Seyoum Wahd, Banafshe Felfeliyan, Yuyue Zhou, Shrimanti Ghosh, Adam
  McArthur, Jiechen Zhang, Jacob~L. Jaremko, and Abhilash Hareendranathan.
\newblock {Sam2Rad}: A segmentation model for medical images with learnable
  prompts.
\newblock \emph{Computers in Biology and Medicine}, 187:\penalty0 109725, 2025.

\bibitem[Wang et~al.(2026)Wang, Liu, Kuang, Wei, Liu, Li, Man, Chen, Tao, Liu,
  Kautz, Zhang, and Yu]{locateanything}
Shihao Wang, Shilong Liu, Yuanguo Kuang, Xinyu Wei, Yangzhou Liu, Zhiqi Li,
  Yunze Man, Guo Chen, Andrew Tao, Guilin Liu, Jan Kautz, Lei Zhang, and
  Zhiding Yu.
\newblock {LocateAnything}: Fast and high-quality vision-language grounding
  with parallel box decoding.
\newblock In \emph{Computer Vision -- {ECCV} 2026}, pages 336--357. Springer,
  2026.

\bibitem[Wolf and Jolion(2006)]{deteval}
Christian Wolf and Jean{-}Michel Jolion.
\newblock Object count/area graphs for the evaluation of object detection and
  segmentation algorithms.
\newblock \emph{International Journal of Document Analysis and Recognition},
  8\penalty0 (4):\penalty0 280--296, 2006.

\bibitem[Wong et~al.(2024)Wong, Rakic, Guttag, and Dalca]{medscribble}
Hallee~E. Wong, Marianne Rakic, John Guttag, and Adrian~V. Dalca.
\newblock {ScribblePrompt}: Fast and flexible interactive segmentation for any
  biomedical image.
\newblock In \emph{Computer Vision -- ECCV 2024}, pages 207--229. Springer,
  2024.

\bibitem[Wu et~al.(2026)Wu, Chen, Zhong, Liu, Su, Wang, Jin, and Ren]{saif}
Ke Wu, Shiqi Chen, Yiheng Zhong, Hengxian Liu, Yingxue Su, Yifang Wang, Junhao
  Jin, and Guangyu Ren.
\newblock {SAIF}: A stability-aware inference framework for medical image
  segmentation with segment anything model.
\newblock \emph{arXiv preprint arXiv:2603.13533}, 2026.

\bibitem[Xie et~al.(2024)Xie, Guan, Jiang, Yi, Ding, Lu, and Zhang]{pasam}
Zhaozhi Xie, Bochen Guan, Weihao Jiang, Muyang Yi, Yue Ding, Hongtao Lu, and
  Lei Zhang.
\newblock {PA-SAM}: Prompt adapter {SAM} for high-quality image segmentation.
\newblock In \emph{Proceedings of the {IEEE} International Conference on
  Multimedia and Expo ({ICME})}, pages 1--6, 2024.

\bibitem[Xu et~al.(2016)Xu, Price, Cohen, Yang, and Huang]{dios}
Ning Xu, Brian~L. Price, Scott Cohen, Jimei Yang, and Thomas~S. Huang.
\newblock Deep interactive object selection.
\newblock In \emph{2016 {IEEE} Conference on Computer Vision and Pattern
  Recognition, {CVPR} 2016, Las Vegas, NV, USA, June 27-30, 2016}, pages
  373--381. {IEEE} Computer Society, 2016.

\bibitem[Xu et~al.(2017)Xu, Price, Cohen, Yang, and Huang]{deepgrabcut}
Ning Xu, Brian Price, Scott Cohen, Jimei Yang, and Thomas Huang.
\newblock Deep {GrabCut} for object selection.
\newblock In \emph{Proceedings of the British Machine Vision Conference
  (BMVC)}, 2017.

\bibitem[Yang et~al.(2026)Yang, Shi, Chen, Sun, Leng, Shi, Cai, and
  Jiang]{medpixel}
Haoyu Yang, Meixing Shi, Zengjie Chen, Haoran Sun, Haitao Leng, Xiaoming Shi,
  Yuxiang Cai, and Yankai Jiang.
\newblock {MedPixel}: A unified pixel-language model for medical reasoning and
  segmentation.
\newblock \emph{arXiv preprint arXiv:2608.09818}, 2026.

\bibitem[Yao et~al.(2024)Yao, Liu, Hu, Lu, Lou, Li, Deng, Arenas, Oguz,
  Schwartz, Byram, and Oguz]{fnpcsam}
Xing Yao, Han Liu, Dewei Hu, Daiwei Lu, Ange Lou, Hao Li, Ruining Deng, Gabriel
  Arenas, Baris Oguz, Nadav Schwartz, Brett~C. Byram, and Ipek Oguz.
\newblock {FNPC-SAM}: Uncertainty-guided false negative/positive control for
  {SAM} on noisy medical images.
\newblock In \emph{Medical Imaging 2024: Image Processing}, page 1292602, 2024.

\bibitem[Zamir et~al.(2019)Zamir, Arora, Gupta, Khan, Sun, Khan, Zhu, Shao,
  Xia, and Bai]{isaid}
Syed~Waqas Zamir, Aditya Arora, Akshita Gupta, Salman Khan, Guolei Sun,
  Fahad~Shahbaz Khan, Fan Zhu, Ling Shao, Gui-Song Xia, and Xiang Bai.
\newblock {iSAID}: A large-scale dataset for instance segmentation in aerial
  images.
\newblock In \emph{Proceedings of the IEEE/CVF Conference on Computer Vision
  and Pattern Recognition (CVPR) Workshops}, pages 28--37, 2019.

\bibitem[Zeng et~al.(2019)Zeng, Zhang, Zhang, Lin, and Lu]{hrsod}
Yi Zeng, Pingping Zhang, Jianming Zhang, Zhe Lin, and Huchuan Lu.
\newblock Towards high-resolution salient object detection.
\newblock In \emph{Proceedings of the IEEE/CVF International Conference on
  Computer Vision (ICCV)}, pages 7233--7242, 2019.

\bibitem[Zhaksylyk et~al.(2025)Zhaksylyk, Almakky, Paranjape, Vedula, Sikder,
  Patel, and Yaqub]{rpsam2}
Nuren Zhaksylyk, Ibrahim Almakky, Jay Paranjape, S.~Swaroop Vedula, Shameema
  Sikder, Vishal~M. Patel, and Mohammad Yaqub.
\newblock {RP-SAM2}: Refining point prompts for stable surgical instrument
  segmentation.
\newblock In \emph{British Machine Vision Conference (BMVC)}, 2025.

\bibitem[Zhang and Xie(2026)]{bloinst}
Li Zhang and Pengtao Xie.
\newblock {BLO-Inst}: Bi-level optimization based alignment of {YOLO} and {SAM}
  for robust instance segmentation.
\newblock \emph{arXiv preprint arXiv:2601.22061}, 2026.

\bibitem[Zhang et~al.(2024)Zhang, Jiang, Guo, Yan, Pan, Dong, Qiao, Gao, and
  Li]{persam}
Renrui Zhang, Zhengkai Jiang, Ziyu Guo, Shilin Yan, Junting Pan, Hao Dong, Yu
  Qiao, Peng Gao, and Hongsheng Li.
\newblock Personalize segment anything model with one shot.
\newblock In \emph{The Twelfth International Conference on Learning
  Representations, {ICLR} 2024, Vienna, Austria, May 7-11, 2024}.
  OpenReview.net, 2024.

\bibitem[Zhang et~al.(2020)Zhang, Liew, Wei, Wei, and Zhao]{iog}
Shiyin Zhang, Jun~Hao Liew, Yunchao Wei, Shikui Wei, and Yao Zhao.
\newblock Interactive object segmentation with inside-outside guidance.
\newblock In \emph{Proceedings of the IEEE/CVF Conference on Computer Vision
  and Pattern Recognition (CVPR)}, pages 12231--12241, 2020.

\bibitem[Zhang et~al.(2026)Zhang, Fu, and Zhao]{camosam2}
Xin Zhang, Keren Fu, and Qijun Zhao.
\newblock {CamoSAM2}: {SAM2}-oriented prompt auto-refinement for video
  camouflaged object detection.
\newblock \emph{IEEE Transactions on Circuits and Systems for Video
  Technology}, 36\penalty0 (11):\penalty0 16683--16695, 2026.

\bibitem[Zheng et~al.(2020)Zheng, Wang, Liu, Li, Ye, and Ren]{diou}
Zhaohui Zheng, Ping Wang, Wei Liu, Jinze Li, Rongguang Ye, and Dongwei Ren.
\newblock Distance-{IoU} loss: Faster and better learning for bounding box
  regression.
\newblock \emph{Proceedings of the AAAI Conference on Artificial Intelligence},
  34\penalty0 (07):\penalty0 12993--13000, 2020.

\bibitem[Zhou et~al.(2017)Zhou, Zhao, Puig, Fidler, Barriuso, and
  Torralba]{ade20k}
Bolei Zhou, Hang Zhao, Xavier Puig, Sanja Fidler, Adela Barriuso, and Antonio
  Torralba.
\newblock Scene parsing through {ADE20K} dataset.
\newblock In \emph{Proceedings of the IEEE Conference on Computer Vision and
  Pattern Recognition}, pages 633--641, 2017.

\bibitem[Zhou et~al.(2024)Zhou, Luo, Ye, Shi, and Chen]{sampd}
Tao Zhou, Wenhan Luo, Qi Ye, Zhiguo Shi, and Jiming Chen.
\newblock {SAM-PD}: How far can {SAM} take us in tracking and segmenting
  anything in videos by prompt denoising.
\newblock \emph{arXiv preprint arXiv:2403.04194}, 2024.

\bibitem[Zou et~al.(2023)Zou, Dou, Yang, Gan, Li, Li, Dai, Behl, Wang, Yuan,
  Peng, Wang, Lee, and Gao]{seginw}
Xueyan Zou, Zi-Yi Dou, Jianwei Yang, Zhe Gan, Linjie Li, Chunyuan Li, Xiyang
  Dai, Harkirat Behl, Jianfeng Wang, Lu Yuan, Nanyun Peng, Lijuan Wang,
  Yong~Jae Lee, and Jianfeng Gao.
\newblock Generalized decoding for pixel, image, and language.
\newblock In \emph{Proceedings of the IEEE/CVF Conference on Computer Vision
  and Pattern Recognition (CVPR)}, pages 15116--15127, 2023.

\end{thebibliography}
}
\end{document}